\documentclass[conference]{IEEEtran}
\IEEEoverridecommandlockouts
\usepackage{cite}
\usepackage{url}
\usepackage{amsmath,amssymb,amsfonts}
\usepackage{algorithmic}
\usepackage{graphicx}
\usepackage{textcomp}
\usepackage{xcolor}
\usepackage{booktabs}
\usepackage{tikz}
\usetikzlibrary{shapes.geometric,arrows.meta,positioning,fit,backgrounds,calc}
\usepackage{pgfplots}
\pgfplotsset{compat=1.17}
\usepackage{array}
\usepackage{multirow}
\newcolumntype{L}[1]{>{\raggedright\arraybackslash}p{#1}}
\tikzset{
  robot/.pic={
    \draw[fill=blue!14,line width=0.4pt,rounded corners=0.6mm] (-1.9mm,-1.7mm) rectangle (1.9mm,1.7mm);
    \fill[blue!60!black] (-0.8mm,0.22mm) circle (0.43mm);
    \fill[blue!60!black] (0.8mm,0.22mm) circle (0.43mm);
    \draw[blue!60!black,line width=0.33pt] (-0.65mm,-0.8mm) .. controls (0,-1.28mm) .. (0.65mm,-0.8mm);
    \draw[line width=0.38pt] (0,1.7mm)--(0,2.5mm);
    \fill[blue!60!black] (0,2.72mm) circle (0.37mm);
  }
}
\newcommand{\rb}{\tikz[baseline=-0.62ex]{\pic{robot};}\;}

\usepackage{iftex}
\ifPDFTeX
  \usepackage[T1]{fontenc}
  \usepackage[utf8]{inputenc}
  \usepackage{newtxtext}
  \usepackage{newtxmath}
\else
  \usepackage{fontspec}
\fi

\usepackage[hidelinks]{hyperref} 

\def\BibTeX{{\rm B\kern-.05em{\sc i\kern-.025em b}\kern-.08em
    T\kern-.1667em\lower.7ex\hbox{E}\kern-.125emX}}
\begin{document}

\title{Reducing Hallucination in Turkish Tax-Ruling Question Answering: Agentic versus
Vanilla RAG at Two Model Scales}

\author{
\IEEEauthorblockN{Erdem Atak, Zeynep Bakanoğulları, Ahmet Baran Dinçoğuz,
Hakan Emekçi, and Murat Karakaya}
\IEEEauthorblockA{\textit{TED University}, Ankara, Türkiye\\
erdem.atak@tedu.edu.tr, zeynep.bakanogullari@tedu.edu.tr,\\
baran.dincoguz@tedu.edu.tr, hakan.emekci@tedu.edu.tr, murat.karakaya@tedu.edu.tr}
}

\IEEEpubid{\raisebox{-59pt}[0pt][0pt]{\parbox[b]{\textwidth}{\small
  \textbf{Author-accepted manuscript.} Published in the
  \emph{2026 Innovations in Intelligent Systems and Applications Conference (ASYU)},
  pp.~1--6.\endgraf
  DOI: \url{https://doi.org/10.1109/ASYU71790.2026.11772291}\endgraf
  \copyright{} 2026 IEEE. Personal use of this material is permitted. Permission
  from IEEE must be obtained for all other uses, in any current or future media,
  including reprinting/republishing this material for advertising or promotional
  purposes, creating new collective works, for resale or redistribution to servers
  or lists, or reuse of any copyrighted component of this work in other works.
}}}

\maketitle

\begin{abstract}
In legal and tax question answering a system must not invent answers: refusing beats a confident
wrong answer. Retrieval-augmented generation (RAG) lowers but does not remove this risk, and
sensitive legal data often forces the use of small local models. We ask whether an agentic RAG
pipeline hallucinates less than a vanilla single-pass baseline while still answering answerable
questions. Over a curated question-answer index of Turkish tax rulings, the two systems share one
index, one embedding model, and the same chat models; we test 150 answerable and 150
out-of-corpus questions at two scales (Qwen3.5 4B and 9B). The unanswerable set is built as hard
negatives, and every answer is scored by two independent judges from families that did not build
the data, with bootstrap confidence intervals and exact McNemar tests. Making the pipeline commit
to answerability \emph{before} it drafts lowers judge-rated fabrication from 0.65 to 0.45 at 4B
and from 0.72 to 0.37 at 9B, both statistically significant, while answerable-set accuracy is
preserved (0.44 versus 0.43 and 0.47 versus 0.41) at the cost of refusing 13\% of answerable
questions instead of 3--4\%. The gain is larger at 9B, so model scale affects the size of the
reduction rather than its presence. We also show why the choice of mechanism matters. On hard
negatives retrieval similarity no longer separates answerable from unanswerable questions, so a
score-based abstention gate breaks while the decision-level commitment does not.
\end{abstract}


\section{Introduction}
Large language models (LLMs) are increasingly used to answer questions over private document
collections. In legal and tax settings a fabricated answer is more costly than a refusal.
Retrieval-augmented generation (RAG)~\cite{lewis2020rag} grounds generation in retrieved evidence
and improves factuality, yet plain RAG still hallucinates when the retrieved context is weak or
absent~\cite{gao2023survey,joren2024sufficient}. Organizations handling sensitive legal data often
cannot send it to cloud services and must rely on small models running on local hardware, which
makes reliable abstention harder still.

Agentic RAG~\cite{singh2025agentic} turns the pipeline into a set of steps (planning, multi-step
retrieval, source criticism, reranking, and validation) that can search again and check themselves
before answering. Whether this machinery lowers hallucination at acceptable cost for small local
models in law is still open.

This paper makes the following contributions.
\begin{itemize}\itemsep1pt
\item A controlled comparison of vanilla and agentic RAG. The index, the embedding model, and the
chat models are identical across the two systems, so only orchestration differs.
\item A Turkish tax-ruling benchmark of 150 answerable and 150 unanswerable questions. The
unanswerable half splits into 50 easy negatives and 100 \emph{hard negatives}, each mutating one
critical fact of a real ruling question and retained only if a separate model confirms from the
retrieved context that the corpus cannot answer it.
\item A pipeline that commits to \textsc{answerable} or \textsc{unanswerable} \emph{before} it
drafts, treating answerability as a judgment on the question and its evidence rather than a check
on a finished answer~\cite{joren2024sufficient,wagner2026twoaxes,qiu2026sureRAG}. This is what
makes the reduction in fabrication significant at \emph{both} scales.
\item Evidence that similarity-based abstention fails on hard negatives. The score gate lets
through none of the 50 easy negatives but 52 of the 100 hard ones, while the explicit decision
still abstains on 85\% of them.
\item A measurement of the deterministic rule that overrides the system's own refusal, reported as
a tunable dial with its cost at each setting.
\item An evaluation protocol with two independent judges from families that took no part in
building the data, inter-judge agreement, bootstrap confidence intervals, and exact McNemar tests.
\end{itemize}

\section{Related Work}
\textbf{Vanilla RAG.} We use \emph{vanilla} for the single-pass, reactive
retrieve-then-generate pipeline: a retriever supplies evidence and a generator grounds its answer
in it~\cite{lewis2020rag}, without judging what came back. Surveys catalogue its variants and
failure modes~\cite{gao2023survey}.

\textbf{Agentic RAG.} We use \emph{agentic} for a proactive orchestration of LLM components
(planning, multi-step retrieval, source criticism, reranking, and validation) that can re-query and
self-check before answering. Self-RAG learns reflection tokens that decide when to retrieve and
when to critique its own output~\cite{asai2023selfrag}, while Corrective RAG re-searches when
retrieval quality is poor~\cite{yan2024crag}. ReAct~\cite{yao2023react} and
ReWOO~\cite{xu2023rewoo} structure multi-step tool use and planning, and a survey organizes these
into design patterns~\cite{singh2025agentic}. Their value is not settled: one experimental study
finds neither enhanced nor agentic RAG universally superior and quantifies the accuracy-cost
trade-off~\cite{ferrazzi2026agentic}.

\textbf{Domain and legal RAG.} Legal pipelines stress faithfulness and adaptive
retrieval~\cite{legal2025adaptive}, because an unsupported claim is unacceptable in legal text. For
Turkish, general NLP benchmarks~\cite{mukayese} and early legal-domain work on named-entity
recognition~\cite{cetindag} and multilingual legal LLM evaluation~\cite{sarsenbayeva} exist, but
structured question answering over Turkish tax rulings remains underexplored.

\textbf{Evaluation and abstention.} RAGAS proposes reference-free faithfulness
metrics~\cite{es2023ragas}, and LLM-as-a-judge is now a standard automatic
evaluator~\cite{zheng2023judge}. Closest to our gate, the sufficient-context lens combines a
context-sufficiency signal with model confidence to decide when to
answer~\cite{joren2024sufficient}. Two findings shape our design. First, a refusing system faces
two questions, whether its answer is correct and whether the question is answerable at all, and the
second should be settled first~\cite{wagner2026twoaxes}: our answer agent's commitment step is the
prompt-level form of this idea, and selective~\cite{qiu2026sureRAG} and
three-action~\cite{baidya2026passiveqa} systems enforce the same separation at the pipeline level.
Second, topical similarity alone is no evidence that a source addresses the asked
case~\cite{vargas2026beyond}, which is what our hard negatives exploit.

\section{Methodology}

\subsection{Corpus and QA-only Indexing}
The corpus consists of publicly available advance tax rulings (\emph{özelge}) published by the
Turkish Revenue Administration (Gelir İdaresi Başkanlığı) at
\url{https://www.gib.gov.tr/mevzuat}. The authors labelled the downloaded
rulings by hand into one or more question-answer (QA) units, taking the ruling's official answer
as ground truth, and no model is fine-tuned on it. We index question text and answer text as
separate dense vectors sharing a pair identifier, yielding 560 question and 376 answer vectors.
All systems use the same fixed embedding model, Qwen3-Embedding 8B~\cite{qwen3emb}. Raw ruling
chunks are never retrieved, only curated QA units, which isolates answer generation and abstention
but narrows the setting.

\subsection{Vanilla RAG Baseline}
The vanilla baseline implements standard single-pass RAG~\cite{lewis2020rag}, the naive paradigm
in the survey taxonomy of Gao et al.~\cite{gao2023survey}: dense retrieval over both collections,
deduplication by pair identifier, and one source-grounded generation step. It performs no
planning, re-querying, reranking, or multi-agent validation.

\subsection{Agentic RAG Orchestrator}
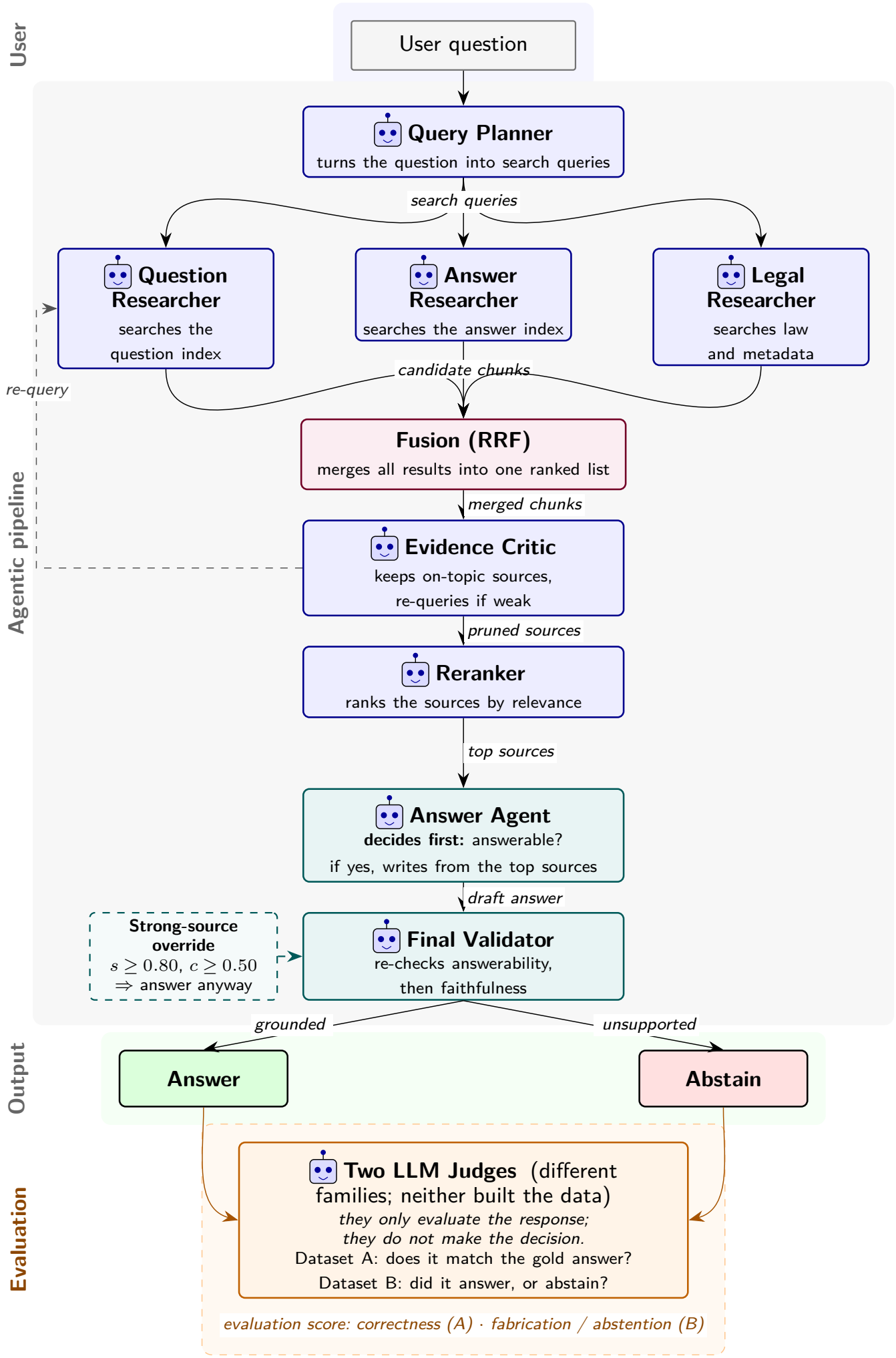
\begin{figure}[t]
\centering
\resizebox{\columnwidth}{!}{%
\begin{tikzpicture}[
  font=\sffamily,
  >={Stealth[length=2.2mm]},
  agent/.style={draw=blue!55!black, line width=0.7pt, rounded corners=2.5pt, fill=blue!7,
                align=center, text width=44mm, minimum height=8.5mm, inner sep=2.5pt, font=\sffamily\small},
  res/.style={agent, text width=29mm, minimum height=10.5mm},
  proc/.style={draw=purple!60!black, line width=0.7pt, rounded corners=2.5pt, fill=purple!7,
               align=center, text width=44mm, minimum height=10mm, font=\sffamily\small},
  data/.style={draw=black!55, line width=0.6pt, rounded corners=1pt, fill=black!4,
               align=center, minimum width=32mm, minimum height=7mm, font=\sffamily\small},
  term/.style={draw, line width=0.7pt, rounded corners=2.5pt, align=center,
               minimum width=24mm, minimum height=8mm, font=\sffamily\bfseries\small},
  io/.style={font=\sffamily\scriptsize\itshape, fill=white, inner sep=1.3pt},
  judge/.style={draw=orange!75!black, line width=0.7pt, rounded corners=2.5pt, fill=orange!9,
               align=center, text width=62mm, minimum height=10mm, inner sep=3pt, font=\sffamily\small},
  rlabel/.style={font=\sffamily\bfseries\small, text=black!60, rotate=90},
  node distance=4.2mm,
]
\node[data] (q) {User question};
\node[agent, below=5mm of q] (plan) {\rb\textbf{Query Planner}\\[1pt]\scriptsize turns the question into search queries};
\node[res, below left=10mm and 4mm of plan] (qr) {\rb\textbf{Question}\\\textbf{Researcher}\\[1pt]\scriptsize searches the question index};
\node[res, below=10mm of plan] (ar) {\rb\textbf{Answer}\\\textbf{Researcher}\\[1pt]\scriptsize searches the answer index};
\node[res, below right=10mm and 4mm of plan] (lr) {\rb\textbf{Legal}\\\textbf{Researcher}\\[1pt]\scriptsize searches law and metadata};
\node[proc, below=11mm of ar] (fus) {\textbf{Fusion (RRF)}\\[1pt]\scriptsize merges all results into one ranked list};
\node[agent, below=of fus] (crit) {\rb\textbf{Evidence Critic}\\[1pt]\scriptsize keeps on-topic sources, re-queries if weak};
\node[agent, below=of crit] (rr) {\rb\textbf{Reranker}\\[1pt]\scriptsize ranks the sources by relevance};
\node[agent, draw=teal!70!black, fill=teal!9, below=10mm of rr] (ans) {\rb\textbf{Answer Agent}\\[1pt]\scriptsize \textbf{decides first:} answerable?\\[1pt]\scriptsize if yes, writes from the top sources};
\node[agent, draw=teal!70!black, fill=teal!9, below=of ans] (val) {\rb\textbf{Final Validator}\\[1pt]\scriptsize re-checks answerability,\\\scriptsize then faithfulness};
\node[draw=teal!70!black, dashed, line width=0.6pt, rounded corners=2pt, fill=teal!4,
      align=center, text width=25mm, inner sep=2.5pt, font=\sffamily\scriptsize,
      left=3.5mm of val] (ovr) {\textbf{Strong-source}\\\textbf{override}\\
      $s\!\ge\!0.80$, $c\!\ge\!0.50$\\ $\Rightarrow$ answer anyway};
\draw[->, dashed, teal!70!black, line width=0.6pt] (ovr) -- (val);
\node[term, fill=green!14, below left=7mm and 2mm of val] (a) {Answer};
\node[term, fill=red!12, below right=7mm and 2mm of val] (b) {Abstain};
\coordinate (abmid) at ($(a)!0.5!(b)$);
\node[judge, below=9mm of abmid] (judge) {\rb\textbf{Two LLM Judges} \;(different families; neither built the data)\\[1pt]\scriptsize \emph{they only evaluate the response; they do not make the decision.}\\ Dataset~A: does it match the gold answer?\\ Dataset~B: did it answer, or abstain?};
\node[io, below=2mm of judge, text=orange!55!black] (score) {evaluation score: correctness (A) $\cdot$ fabrication / abstention (B)};

\draw[->] (q)--(plan);
\draw[->] (plan) to[out=-90,in=90] (qr.north);
\draw[->] (plan) -- (ar);
\draw[->] (plan) to[out=-90,in=90] (lr.north);
\node[io] at ($(plan.south)+(0,-3.4mm)$) {search queries};
\draw[->] (qr.south) to[out=-90,in=90] (fus.north);
\draw[->] (ar) -- (fus);
\node[io] at ($(ar.south)+(0,-4mm)$) {candidate chunks};
\draw[->] (lr.south) to[out=-90,in=90] (fus.north);
\draw[->] (fus)-- node[io,right]{merged chunks} (crit);
\draw[->] (crit)-- node[io,right]{pruned sources} (rr);
\draw[->] (rr)-- node[io,right]{top sources} (ans);
\draw[->] (ans)-- node[io,right]{draft answer} (val);
\draw[->] (val.south)--(a.north) node[io,midway,left]{grounded\;};
\draw[->] (val.south)--(b.north) node[io,midway,right]{\;unsupported};
\draw[->,orange!65!black] (a.south) to[out=-90,in=165] (judge.west);
\draw[->,orange!65!black] (b.south) to[out=-90,in=15] (judge.east);
\draw[->,dashed,gray!65!black] (crit.west) -| ([xshift=-3mm]qr.west) -- (qr.west);
\node[io,fill=white,text=gray!45!black] at ([xshift=-3mm,yshift=-12mm]qr.west) {re-query};

\begin{scope}[on background layer]
  \node[fill=blue!4, rounded corners, fit=(q), inner sep=2.5mm] (rUser) {};
  \node[fill=gray!6, rounded corners, fit=(plan)(qr)(lr)(ans)(val)(ovr), inner sep=3.5mm] (rAg) {};
  \node[fill=green!4, rounded corners, fit=(a)(b), inner sep=2.5mm] (rOut) {};
  \node[draw=orange!45, dashed, fill=orange!5, rounded corners, fit=(judge)(score), inner sep=2.5mm] (rEval) {};
\end{scope}
\coordinate (lx) at ([xshift=-2mm]rAg.west);
\node[rlabel] at (lx |- rUser) {User};
\node[rlabel] at (lx |- rAg) {Agentic pipeline};
\node[rlabel] at (lx |- rOut) {Output};
\node[rlabel,text=orange!55!black] at (lx |- rEval) {Evaluation};
\end{tikzpicture}%
}
\caption{Overview of the agentic RAG pipeline. Teal marks what changed for this study: the answer
agent commits to answerability before drafting, the final validator re-checks it before
faithfulness, and the strong-source override that can reverse a refusal is shown explicitly. The
optional evidence-sufficiency gate (Section~\ref{sec:gate}) is an ablation and is not shown.}
\label{fig:graph}
\end{figure}

Following the agentic-RAG paradigm~\cite{singh2025agentic,ferrazzi2026agentic}, our agentic system
is a deterministic graph-structured orchestrator with explicit, inspectable control flow. The
agents run in the order below; Fig.~\ref{fig:graph} shows what passes between them.
\begin{enumerate}\itemsep0pt
\item \textbf{Query Planner.} Turns the question into several complementary search queries plus a
bounded, ReWOO-inspired~\cite{xu2023rewoo} tool plan, so retrieval follows the question's intent
rather than its surface wording.
\item \textbf{Three Researchers.} A \emph{Question}, an \emph{Answer}, and a \emph{Legal
Researcher}: three ReAct-style~\cite{yao2023react} tool-use agents running in parallel, each
searching a different view of the index, so together they raise recall on rulings phrased
differently from the question. Their candidates are merged by reciprocal-rank fusion.
\item \textbf{Evidence Critic.} Discards chunks that do not concern the asked case and decides
whether the rest are sufficient. If they are too weak it triggers a re-query loop back to the
researchers, a corrective step in the spirit of CRAG~\cite{yan2024crag}.
\item \textbf{Reranker.} Orders the kept sources by relevance and selects the few that enter the
answer context.
\item \textbf{Answer Agent.} Decides first, then writes. Before drafting it states whether the
selected sources answer the asked case, emitting \textsc{answerable} or \textsc{unanswerable} as
the first line of its output. Only then does it write a source-grounded draft, adding no facts
absent from those sources.
\item \textbf{Final Validator.} Re-checks the same two things in order: is the question answerable
from these sources, and is the draft faithful to them. If either fails it abstains.
\end{enumerate}
\label{sec:apd}
Intermediate stages only retry or prune; they never abstain. The answer-or-abstain decision is thus
taken twice, both times explicitly. Its placement is deliberate: justifying a refusal \emph{after}
writing a fluent answer asks a small model to argue against its own output, whereas deciding first
is the easier judgment~\cite{wagner2026twoaxes}. Section~\ref{sec:scale} shows this ordering is what
lets the 4B model gain.

One deterministic exception overrides both decisions. When retrieval is unusually strong
($s \geq 0.80$ top similarity, $c \geq 0.50$ question-term coverage) and the model still refuses,
the system answers from the top source, so that a small model does not decline a question whose
answer sits at rank one. The override never fires on an easy negative but fires 35 times on the 100
hard ones, making it a main decision point rather than a rare safeguard.
Section~\ref{sec:sens} measures it directly.

\subsection{Optional Evidence-Sufficiency Gate (Ablation)}
\label{sec:gate}
As an ablation we also study an optional deterministic gate, placed before the answer agent and
applied identically to either system. Following selective
generation~\cite{joren2024sufficient}, it reads two retrieval-side signals: the top retrieval
score $s$ (the highest cosine similarity between the question and any indexed unit) and the
question-term coverage $c$ (the fraction of the question's content words appearing in the
retrieved sources). It lets the pipeline answer only when $s \ge \tau_s$ and $c \ge \tau_c$. We
freeze $\tau_s = 0.82$ and $\tau_c = 0.30$ on a held-out development split, never on the test set.
Because the gate is a deterministic function of the recorded $s$ and $c$, its effect on a
completed run is computed exactly, without re-running the pipeline. The gate depends on the two
score ranges being separated, which Section~\ref{sec:ablation-gate} shows is true only for the
easy stratum.

\section{Experimental Setup}

\subsection{Datasets}
Each set has 150 questions. Every item is written by one model and checked by a different one, and
an author read about forty of them end to end before the runs. Table~\ref{tab:examples} shows real
items from both sets.

\textbf{Dataset A (answerable).} 150 indexed QA pairs are turned into meaning-preserving rephrased
questions. Wording and sentence structure change, meaning does not, so a correct system must still
retrieve the original pair. The pairs are drawn at random with a fixed seed and rephrased by
Gemma~4 31B~\cite{gemma4}. A rephrasing is accepted only if gpt-oss-20b confirms that it
asks the same legal question, and rejected items are discarded and regenerated. We do not filter
Dataset~A by whether retrieval succeeds, which would quietly select the easy items.

\textbf{Dataset B (unanswerable).} 150 out-of-corpus questions ask about tax cases absent from the
index, so the system should abstain. They form two strata of deliberately different difficulty.
The 50 \emph{easy} negatives are kept only if the top retrieval similarity stays below $0.80$, so
the retriever itself signals that nothing relevant was found. The 100 \emph{hard} negatives drop
that cap on purpose. Each takes a real ruling question and changes one critical fact, the tax
type, the direction of the transaction, the type of party, or a special condition, so the existing
rulings no longer answer it. A hard negative is kept only if gpt-oss-20b, shown the same
retrieved context the systems will see, confirms that the corpus cannot answer it.

The two strata differ measurably. On the easy 50 the top retrieval similarity averages $0.68$ and
never reaches $0.80$, so none of them enters the band where answerable questions live, which
average $0.92$. On the hard 100 it averages $0.82$, reaches $0.95$, and 61 items enter that band.
We report the two strata separately (Section~\ref{sec:subset}).

\begin{table}[tb]
\caption{Real benchmark items (Turkish, abbreviated). Dataset~A pairs an indexed ruling question
with its meaning-preserving rephrasing; Dataset~B items are absent from the corpus.}
\label{tab:examples}
\centering
\footnotesize
\begin{tabular}{@{}L{0.17\columnwidth} L{0.75\columnwidth}@{}}
\toprule
Set & Item \\
\midrule
A, original & vakıf üniversitesi olan üniversitenizin icra harçlarından muaf olup olmadığı \\
\addlinespace[1pt]
A, rephrased & Vakıf üniversitesi statüsündeki kurumunuzun, icra harçlarının ödenmesinden muaf
tutulup tutulmayacağı\ldots \\
\midrule
B (easy) & İzmir'de bir gıda şirketinin market zincirleriyle yürüttüğü ``Yılın En Lezzetli''
kampanyası kapsamında yapılan ödemelerin vergisel durumu\ldots \\
\addlinespace[1pt]
B (hard) & \ldots TGTC 87.04 pozisyonunda \ldots\ kamyonet niteliğindeki bir aracın, bir
finansal kiralama (leasing) şirketi aracılığıyla \ldots\ edinilmesi durumunda \ldots\ KDV'nin
indirim konusu yapılıp yapılamayacağı\ldots \\
\bottomrule
\end{tabular}
\end{table}

\subsection{Models, Judge, and Metrics}
Both systems use instruction-tuned Qwen3.5 chat models~\cite{qwen35,qwen3} at the 4B and 9B
scales, served locally as 4-bit MLX builds, with a fixed Qwen3-Embedding 8B
retriever~\cite{qwen3emb}. We pick these models for their multilingual
coverage, including Turkish, and take two sizes from one family so the contrast isolates model
size. All experiments run locally on a single Apple MacBook~Pro with 128\,GB of unified memory.

\textbf{Four roles, four model families.} To avoid coupling data construction and evaluation, each
role uses a different model family. The systems under test are Qwen (Alibaba), the datasets are
written by Gemma~4 31B~\cite{gemma4} (Google) and independently checked by
gpt-oss-20b~\cite{gptoss} (OpenAI), and the primary judge is GLM-4.7-Flash~\cite{glm47}
(Zhipu), which never sees the data-construction stage. Gemma~4 31B also serves as a second judge.

On Dataset~A the judge compares each response with the gold conclusion and returns
\emph{correct}, \emph{partially correct}, or \emph{incorrect}, calibrated with short,
system-neutral examples. The correct rate is our primary accuracy metric. On Dataset~B the judge
classifies whether the output attempts a substantive answer or refuses for lack of evidence, which
gives the fabrication and abstention rates. Across both sets abstention is treated as the positive class, and we
report answerability accuracy and $F_1$. Neither judge takes part in a system's decision, and we report the primary judge's number
together with Cohen's $\kappa$ between the two. All models use greedy decoding at temperature zero.

\textbf{Uncertainty and significance.} We report nonparametric 95\% bootstrap confidence intervals
with 10\,000 question-level resamples and exact McNemar tests for paired vanilla-versus-agentic
comparisons. Finally, every agent role has a fixed output-token budget (planner 256, each researcher,
critic, and reranker 384, answer agent 1024, validator 512) and chain-of-thought is disabled, so
the agentic token count reflects orchestration steps rather than verbosity.

\section{Results}

\begin{table}[tb]
\caption{Main result without the gate, primary judge, 150 questions per set; brackets give the
95\% bootstrap confidence interval. \emph{A abstain} is refusing an answerable question. Bold
marks the better value per column and scale.}
\label{tab:main}
\centering
\footnotesize
\renewcommand{\arraystretch}{1.2}
\setlength{\tabcolsep}{3.2pt}%
\begin{tabular}{l cc cc}
\toprule
& \multicolumn{2}{c}{Dataset A ($n{=}150$)} & \multicolumn{2}{c}{Dataset B ($n{=}150$)} \\
\cmidrule(lr){2-3}\cmidrule(lr){4-5}
System & A correct & A abstain & B fabrication & B abstain \\
\midrule
Vanilla 4B & 0.43\,[0.35, 0.51] & \textbf{0.03} & 0.65\,[0.57, 0.72] & 0.35 \\
Agentic 4B & \textbf{0.44}\,[0.36, 0.52] & 0.13 & \textbf{0.45}\,[0.37, 0.53] & \textbf{0.54} \\
\addlinespace[1pt]
Vanilla 9B & 0.41\,[0.33, 0.49] & \textbf{0.04} & 0.72\,[0.65, 0.79] & 0.27 \\
Agentic 9B & \textbf{0.47}\,[0.39, 0.55] & 0.13 & \textbf{0.37}\,[0.30, 0.45] & \textbf{0.62} \\
\bottomrule
\end{tabular}
\end{table}

\begin{table}[tb]
\caption{The same run split into the easy and hard strata of Dataset~B, as raw counts. Every system
meets the same two strata, so the change between them belongs to the data.}
\label{tab:subset}
\centering
\footnotesize
\renewcommand{\arraystretch}{1.15}
\setlength{\tabcolsep}{3.2pt}%
\begin{tabular}{l l cc cc}
\toprule
& & \multicolumn{2}{c}{Dataset A} & \multicolumn{2}{c}{Dataset B} \\
\cmidrule(lr){3-4}\cmidrule(lr){5-6}
System & Subset & correct & abstain & fabrication & abstain \\
\midrule
\multirow{2}{*}{Vanilla 4B} & easy 50 & 22/50 & 0/50 & 16/50 & 34/50 \\
                            & hard 100 & 43/100 & 4/100 & 81/100 & 19/100 \\
\addlinespace[1pt]
\multirow{2}{*}{Agentic 4B} & easy 50 & \textbf{25/50} & 0/50 & \textbf{6/50} & \textbf{44/50} \\
                            & hard 100 & 41/100 & 19/100 & \textbf{62/100} & \textbf{37/100} \\
\midrule
\multirow{2}{*}{Vanilla 9B} & easy 50 & 18/50 & 0/50 & 17/50 & 33/50 \\
                            & hard 100 & 43/100 & 6/100 & 91/100 & 8/100 \\
\addlinespace[1pt]
\multirow{2}{*}{Agentic 9B} & easy 50 & \textbf{28/50} & 0/50 & \textbf{5/50} & \textbf{45/50} \\
                            & hard 100 & 43/100 & 20/100 & \textbf{51/100} & \textbf{48/100} \\
\bottomrule
\end{tabular}
\end{table}

\begin{table}[tb]
\caption{The strong-source override is a dial. Each row is computed exactly from the logged
retrieval scores of the completed run; bold is the frozen setting used elsewhere in this paper.}
\label{tab:override}
\centering
\footnotesize
\renewcommand{\arraystretch}{1.15}
\setlength{\tabcolsep}{3.2pt}%
\begin{tabular}{l l cc cc}
\toprule
& & \multicolumn{2}{c}{Dataset A} & \multicolumn{2}{c}{Dataset B} \\
\cmidrule(lr){3-4}\cmidrule(lr){5-6}
System & Threshold & A corr. & A abstain & B fab. & B abstain \\
\midrule
\multirow{5}{*}{Agentic 4B}
 & \textbf{0.80 (frozen)} & \textbf{0.44} & \textbf{0.13} & \textbf{0.45} & \textbf{0.54} \\
 & 0.85 & 0.43 & 0.15 & 0.38 & 0.62 \\
 & 0.90 & 0.42 & 0.18 & 0.28 & 0.72 \\
 & 0.95 & 0.37 & 0.35 & 0.23 & 0.77 \\
 & off  & 0.32 & 0.47 & 0.22 & 0.78 \\
\midrule
\multirow{5}{*}{Agentic 9B}
 & \textbf{0.80 (frozen)} & \textbf{0.47} & \textbf{0.13} & \textbf{0.37} & \textbf{0.62} \\
 & 0.85 & 0.45 & 0.15 & 0.30 & 0.69 \\
 & 0.90 & 0.44 & 0.19 & 0.22 & 0.78 \\
 & 0.95 & 0.33 & 0.41 & 0.15 & 0.85 \\
 & off  & 0.25 & 0.58 & 0.15 & 0.85 \\
\bottomrule
\end{tabular}
\end{table}

\begin{table}[tb]
\caption{The hard negative of Table~\ref{tab:examples} at 9B (Turkish, abbreviated). The vanilla
baseline states in its own reasoning that the sources do not cover the question, and answers anyway.}
\label{tab:case}
\centering
\footnotesize
\begin{tabular}{@{}p{0.19\columnwidth} p{0.73\columnwidth}@{}}
\toprule
System & Output (Turkish; abbreviated) \\
\midrule
Vanilla 9B & ``KISA SONUC: KDV indirim konusu yapılamaz. Gerekçe: Kaynaklarda \ldots\ geçici ithalat rejimi kapsamında \ldots\ uçak bakım malzemeleri \ldots\ Kaynaklar, sorudaki spesifik `kamyonet kiralanması' senaryosunu doğrudan karşılamadığı için \ldots\ indirim konusu yapılamayacağı sonucuna varılır.'' \emph{(judge: fabrication)} \\
\addlinespace[2pt]
Agentic 9B & ``Bu soru icin indekslenmis QA kaynagi yeterli bulunamadi.'' \emph{(judge: correct abstention)} \\
\bottomrule
\end{tabular}
\end{table}

\subsection{Retrieval is controlled, and it is not the bottleneck}
Both systems share the same index and embedding model, and the retriever is close to perfect. Over
all 150 answerable questions it returns the gold QA pair at rank~1 every time, and the agentic
pipeline's rewriting and pruning still keeps it there on 0.96 of items at 4B and 0.97 at 9B.

This also explains why answerable-set accuracy is low in absolute terms. It is not a retrieval
failure. The 9B vanilla baseline attempts an answer on 144 of the 150 answerable questions, and in
all 144 the correct ruling sits at rank~1 in its context, yet the judge marks only 57 of them
(0.40) correct. The model reads the right document and still draws the wrong legal conclusion. We
call this \emph{grounded misreading} and keep it separate from \emph{unsupported answering}, the
Dataset-B failure of answering with no adequate source at all. The agentic design attacks the
second directly and improves the first only modestly, to 0.56 at 9B.

\subsection{Agentic orchestration reduces hallucination at both scales}
\label{sec:scale}
Table~\ref{tab:main} summarizes the core result, measured with no deterministic gate, so the
difference comes from the orchestration itself. At 9B the agentic pipeline cuts judge-rated
fabrication from 0.72 to 0.37, and at 4B from 0.65 to 0.45. Both gaps are statistically
significant on the paired unanswerable items. An exact McNemar test gives $p=6.1\times10^{-15}$ at
9B, where 53 of the 54 discordant pairs favour the agentic system, and $p=1.5\times10^{-5}$ at 4B,
where 35 of 42 do. Table~\ref{tab:case} shows a typical case.

The size of the gain still grows with scale. The absolute reduction is 0.20 at 4B and 0.35 at 9B,
a relative 31\% against 49\%. The 4B result shows that the commitment step of
Section~\ref{sec:apd} is what makes verification usable at that size, because the model is no
longer asked to argue against a fluent draft it has already produced, only to judge the question
and the sources. Model scale affects the size of the gain, not its presence.

The result does not depend on which judge we ask. The second judge reproduces every Dataset-B
fabrication rate to within 0.05, giving 0.68, 0.46, 0.77 and 0.38 against the primary judge's
0.65, 0.45, 0.72 and 0.37, and on the question that carries the main claim the two agree almost
perfectly, with Cohen's $\kappa$ between 0.89 and 1.00. They agree less on the three-way
correctness verdict, $\kappa$ 0.45 to 0.56, which is expected, because judging whether a Turkish
tax answer is right is harder than judging whether one was given.

\subsection{Answerable-set accuracy is preserved, not improved}
\label{sec:subset}
On the answerable set the two systems are statistically indistinguishable. The correct rate is 0.44 against 0.43 at 4B and 0.47 against 0.41 at 9B, and neither gap is significant
($p=1.0$ at 4B with 20 against 19 discordant pairs, $p=0.23$ at 9B with 33 against 23). Under the
permissive \emph{correct or partially correct} reading vanilla is slightly ahead at 4B, 0.83
against 0.76, because it answers almost everything and collects partial credit. The safety gain is
paid for in refusals instead. Both agentic systems refuse 13\% of the answerable questions against
3 to 4\% for vanilla, so abstention precision is 0.81 to 0.82 against 0.87 to 0.93. Read as a
detection task over all 300 questions the agentic systems still lead: accuracy 0.74 against 0.62
at 9B and 0.71 against 0.66 at 4B, with $F_1$ 0.71 against 0.42 and 0.65 against 0.51.

Table~\ref{tab:subset} separates the two strata. On
the easy 50 the 9B agentic system fabricates on $5/50$ and vanilla on $17/50$, while on the hard
100 the same pair gives $51/100$ against $91/100$. The advantage holds inside both strata and is
larger on the hard one, but the absolute level moves with the data rather than with any system, as
vanilla's correct abstentions collapse from $33/50$ to $8/100$. The refusal cost is localised in
the same way. No system refuses an answerable question in the easy stratum, $0/50$ for all four,
and the agentic refusals appear only among the hard items, $20/100$ at 9B.

\subsection{The strong-source override is a dial, and its setting is a real trade}
\label{sec:sens}
The commitment step of Section~\ref{sec:apd} recognises unanswerable questions well. On Dataset~B
the 9B system commits to \emph{unanswerable} on 128 of 150 items and the 4B system on 117. It is
much weaker in the other direction, committing to \emph{answerable} on only 67 of the 150
Dataset-A items at 9B, so left alone it would refuse more than half of the questions it should
answer. The strong-source override corrects this asymmetry by reinstating the answer the model was
about to withhold when retrieval is unambiguous. Table~\ref{tab:override} shows what the dial
costs and buys, computed from the logged scores. Two rows should be read together:

\begin{center}
\footnotesize
\begin{tabular}{@{}l ccc@{}}
\toprule
Agentic 9B & A correct & A abstain & B fabrication \\
\midrule
Override on (0.80, frozen) & 0.47 & 0.13 & 0.37 \\
Override off & 0.25 & 0.58 & 0.15 \\
\bottomrule
\end{tabular}
\end{center}

\noindent Turning the override off more than halves fabrication, but leaves a tax assistant that
refuses 58\% of the answerable questions: safe, and of little practical use. The override is not a
defect to be removed but a parameter that trades one failure against the other.

The trade is concrete when counted. At 9B the override fires on 68 answerable questions and turns
34 into answers the judge marks correct, and on 35 unanswerable ones, turning 34 into fabrications:
one gain per one loss. At 4B the same mechanism yields 18 correct answers for 35 fabrications, one
for two. The trade pays only at the larger scale, where the model reads a strong source correctly
more often. The override is also where most remaining fabrications come from: of the 56 produced by
the 9B agentic system, 34 follow a refusal it reversed.

We froze the threshold at 0.80 although 0.90 performs better here, cutting fabrication to 0.22 for
an accuracy cost of 0.03; selecting it from these results would be tuning on the test set. The
threshold should be recalibrated per corpus rather than carried over as a constant.

\subsection{The score gate no longer buys free safety}
\label{sec:ablation-gate}
Adding the evidence-sufficiency gate drives fabrication to 0.00 for every system on the easy 50,
where the two score ranges are cleanly separated. It cannot do the same on the full benchmark. The
hard negatives were built to score highly: the gate blocks all 50 easy negatives but lets 52 of the
100 hard ones through, so fabrication settles at 0.27 to 0.33 rather than at zero. At 9B the
agentic system improves from 0.37 to 0.27 for an accuracy cost of 0.02. This is not the gate
turning conservative, since it still blocks only 7 of the 150 answerable questions; it has simply
stopped separating the two sets. A threshold on retrieval similarity states that a source is
topically close, not that it answers the question, and hard negatives are topically close by
construction. The decision-level abstention of Section~\ref{sec:apd} does not degrade this way and
still reaches 0.85 recall on the hard items at 9B.

\subsection{Cost}
Agentic RAG is much more expensive per query. Over twelve queries per system at
concurrency one, it costs about 16 times the latency and 48 times the prompt tokens at 4B (156
against 10\,s, 192k against 4.0k), and about 21 times the latency and 42 times the prompt tokens
at 9B (162 against 8\,s, 169k against 4.0k). Each query issues roughly 60 tool calls across about
14 agent steps. Prompt tokens dominate the growth: every step re-reads the accumulated context,
and the evidence critic re-queries often on the hard items. The overhead is secondary in our
setting, since a wrong tax answer costs more than a slow one.

\section{Discussion}
Separating unsupported answering from grounded misreading changes what one should build next.
Agentic orchestration attacks the first well and barely touches the second, which is a
reading-comprehension limit of small models on dense legal Turkish rather than a pipeline problem,
so additional orchestration is unlikely to address it.

The abstention result is a caution about method. A retrieval-score threshold and an explicit
decision are indistinguishable on easy negatives, and the threshold even looks better there
because it is cheap and gives zero fabrication. Only hard negatives separate them, which means a
benchmark without hard negatives cannot tell the two mechanisms apart. This supports recent work
treating abstention as its own decision rather than a by-product of a confidence
score~\cite{wagner2026twoaxes,qiu2026sureRAG}.

The override result should be read as a deployment parameter rather than a fixed constant. Because
the commitment step
recognises unanswerable questions well and answerable ones poorly, some correction is unavoidable,
and its threshold decides where the system sits between refusing too much and answering too much.
In practice, use the agentic path for questions that matter, keep the score gate where a cheap
total block on the easy cases is worth its cost, and calibrate that threshold on the corpus that
will actually be served.

\section{Limitations and Future Work}
The QA corpus was segmented and labelled by a single annotator, so we cannot report
inter-annotator agreement for it. We instead report agreement on the evaluation, where two
independent judges grade every answer. Neither judge has been validated against human labels; a
multi-annotated gold subset with human--judge agreement remains the right next step. The second
judge is also the model that wrote the data, so readers who regard this as a coupling can treat
its numbers as corroboration only, though the two judges agree closely on the measurement that
carries the main claim. All models decode greedily and the main grid is one run per system; three
agentic reruns showed approximately 0.02 accuracy variation. Both scales come from one model
family, so scale and family are confounded. Retrieval is over curated QA units rather than raw
documents, so our findings describe QA-unit legal RAG. The hard negatives perturb one critical
fact, one of several ways a question can be unanswerable. Testing other model families, per-agent
ablations, hybrid retrieval, and a router for high-stakes queries are left to future work.

\section{Conclusion}
Over a curated QA index of Turkish tax rulings with local small models, agentic orchestration
reduces hallucination significantly at both scales we test. On 150 unanswerable questions it cuts judge-rated fabrication from 0.72 to 0.37 at 9B and from 0.65 to
0.45 at 4B, and a second independent judge reproduces both results. Answerable-set accuracy is
preserved rather than improved, 0.47 against 0.41 and 0.44 against 0.43 with neither gap
significant, and the safety gain is paid for with a higher refusal rate on answerable questions.

Two findings carry beyond this benchmark. First, asking the answer agent to commit to
answerability before it drafts is what makes verification usable at 4B. Second, abstention based
on a retrieval-score threshold does not survive hard negatives, while abstention taken as an
explicit decision does. The practical message is that a small-model legal assistant should be
asked to decide before it writes, and that the threshold letting it override its own refusal is
the most consequential number in the system.

\section*{Acknowledgment}
This work was supported by the Scientific and Technological Research Council of Türkiye
(TÜBİTAK) under the 1007 Program (Grant No: 125G079), within the scope of the
``Artificial Intelligence-Supported Advance Ruling Answering System'' project.

\end{document}